\documentclass[twoside,11pt]{article}

\usepackage{blindtext}

\let\origbibliographystyle\bibliographystyle
\renewcommand{\bibliographystyle}[1]{}
\usepackage[abbrvbib,preprint]{jmlr2e}
\let\bibliographystyle\origbibliographystyle

\setcitestyle{numbers,square,comma}

\let\citet\citep
\usepackage[T1]{fontenc}

\usepackage{wrapfig}
\usepackage{xcolor}
\usepackage{booktabs}
\usepackage{array}
\usepackage{float}
\usepackage{amsmath}

\newcolumntype{P}[1]{>{\raggedright\arraybackslash}p{#1}}

\DeclareRobustCommand{\Krum}{\texorpdfstring{\textsc{Krum}}{Krum}}

\usepackage{lastpage}
\jmlrheading{1}{2026}{1-\pageref{LastPage}}{}{}{00-000}{Sébastien Rouault, Arthur Danjou, Mohamad-Ammar Said, Peva Blanchard and El-Mahdi El-Mhamdi}

\ShortHeadings{\Krum{}, the library}{Rouault, Danjou, Said, Blanchard and El-Mhamdi}
\firstpageno{1}

\begin{document}

\title{\Krum{}, \emph{the Library}: Automated Byzantine Machine Learning Experiments in Python with Orchestration}

\author{
    \name Sébastien Rouault \email sebastien@calicarpa.com \\
    \name Arthur Danjou \email arthur.danjou@polytechnique.edu \\
    \name Mohamad-Ammar Said \email mohamad-ammar.said@polytechnique.edu \\
    \name Peva Blanchard \email pblanchard@kleis.ch \\
    \name El-Mahdi El-Mhamdi \email el-mahdi.el-mhamdi@polytechnique.edu
}

\maketitle

\begin{abstract}%

We present \Krum{}, an MIT-licensed, open-source Python library for Byzantine-resilient distributed machine learning built on PyTorch, organized in three layers.
\texttt{Primitives} provide state-of-the-art gradient aggregation rules, attacks, and a continuum of data partitioners, together with a zero-copy model wrapper, behind stateless, extensible interfaces.
\texttt{Simulations} faithfully reproduce three published experimental protocols across both centralized and decentralized topologies.
\texttt{Orchestration}, \Krum{}'s key differentiator, accepts user-defined experiment functions, automatically tracks run parameters and typed metrics, and produces ready-to-analyze result tables from full parameter sweeps, re-running only stale runs.
\Krum{} is available at \url{https://github.com/calicarpa/krum}.

\end{abstract}


\section{Introduction}

Byzantine-resilient distributed machine learning~\citep{blanchard2017machine} has produced a substantial body of gradient aggregation rules~\citep{karimireddy2020byzantine, wang2025federated, elmhamdi2018hidden, portnoy2022towards}, attack strategies~\citep{baruch2019alie}, and theoretical guarantees~\citep{blanchard2017machine, chen2018distributed}. As the field matures~\citep{el2020robust, rouault2022practical, gaucher2026, bouhata2025byzantine}, however, experiments depend on a growing number of interacting parameters (architecture, dataset, number of workers, topology, attack, aggregation rule, \emph{etc.}), 
and a modern experimental project can comprise hundreds of reproducible runs, each tracking different custom metrics and indicators, which calls for a good \emph{orchestrator}. Reproducing results across papers becomes increasingly difficult: each paper makes distinct implementation choices that are rarely isolated in reusable components. Existing software libraries~\citep{byzfl, fedlab, blades, flbyzlib, byzpy} address parts of this challenge, but none, to our knowledge, provides a unified framework that spans the full range of aggregation rules, attacks, and, most importantly, experimental protocols and parameter-sweep orchestration.
    
We introduce \Krum{}, an MIT-licensed Python library for Byzantine-resilient distributed machine learning built on PyTorch, with source code and tutorials at \url{https://github.com/calicarpa/krum}. \Krum{} organizes its functionality into three layers: \texttt{Primitives}, with gradient aggregation rules (Krum, MultiKrum, Bulyan, GeoMed, \emph{among others}), attacks (ALIE, SignFlip, \emph{among others}), data partitioners covering IID and non-IID settings, and extensible interfaces (Section~\ref{sec:library-section}, Appendix~\ref{app:algorithms}); \texttt{Simulations}, with faithful reproductions of three seminal protocols~\citep{blanchard2017machine, elmhamdi2018hidden, farhadkhani2023monna} covering centralized and decentralized topologies and consuming per-worker datasets produced by the partitioners; and \texttt{Orchestration}, with programmatic declaration of experiment parameters, typed metrics collected over time with dtype enforced per channel, and results that are easily accessible for further analysis or plotting.

\section{The \Krum{} Library}
\label{sec:library-section}

\Krum{} is a Python library for Byzantine-resilient distributed machine learning built on PyTorch.
The next subsections describe just enough of each layer to situate \Krum{} within related software in Section~\ref{sec:comparison-section}.

\subsection{Primitives}
\label{ref:primitives-section}

\begin{table}[!htbp]
  \centering
  \footnotesize
  \setlength{\tabcolsep}{3pt}
  \begin{tabular*}{\linewidth}{@{\extracolsep{\fill}} >{\raggedright\arraybackslash}p{3.3cm} >{\raggedright\arraybackslash}p{11.4cm}}
    \toprule
    \textbf{Feature} & \textbf{Description} \\
    \midrule
    Stateless aggregators and attacks & Single classmethod per class (\texttt{aggregate} for aggregators, \texttt{generate} for attacks); no instance state; optional pre-allocated \texttt{out} buffer \\
    Model wrapper & Zero-copy flat views of parameters and gradients for any \texttt{torch.nn.Module} \\
    Standard architectures & 6 ready-to-use models from the literature (MLPs and CNNs for MNIST, CIFAR-10, Spambase; Appendix~\ref{app:algorithms}) \\
    Data partitioners & 4 partitioners through a unified interface (IID, PerLabels, Dirichlet, Mixing), returning a list of datasets with one dataset per worker \\
    Extensibility & New aggregator, attack, or partitioner via a single method implementation \\
    \bottomrule
  \end{tabular*}
  \caption{Design features of the \Krum{} library: primitives.}
  \label{tab:features-primitives}
\end{table}

The \texttt{Primitives} package provides the stateless building blocks of Byzantine-resilient learning on PyTorch tensors.
Each aggregator exposes \texttt{aggregate} and each attack \texttt{generate} as a single stateless classmethod, with an optional pre-allocated \texttt{out} buffer that avoids extra allocation; extensions implement a single method of \texttt{Aggregator}, \texttt{Attack}, or \texttt{DataPartitioner}.
A \texttt{Model} wrapper exposes any \texttt{torch.nn.Module} as zero-copy flat views of parameters and gradients. The wrapper allocates a single contiguous buffer once, then shares it across all parameters and gradients without per-access copies.
The non-IID partitioners interpolate between the IID regime and the pathological single-class regime: granularity $\lambda \in [0,1]$ for PerLabels, concentration $\alpha$ for Dirichlet, and interpolation $\gamma \in [0,1]$ between any two partitioners for Mixing.
Table~\ref{tab:features-primitives} summarizes the primitives layer.

\subsection{Simulations}
\label{sec:simulations-section}

\begin{table}[!htbp]
  \centering
  \footnotesize
  \setlength{\tabcolsep}{3pt}
  \begin{tabular*}{\linewidth}{@{\extracolsep{\fill}} >{\raggedright\arraybackslash}p{3.6cm} >{\raggedright\arraybackslash}p{11.4cm}}
    \toprule
    \textbf{Feature} & \textbf{Description} \\
    \midrule
    Paper-faithful protocols & 3 protocols reproducing training conditions reported in the original papers \\
    Centralized and decentralized & Parameter-server and peer-to-peer (MoNNA) with worst-case \texttt{all} and gossip \texttt{sampled} Byzantine reach \\
    Per-worker data handling & Partitioning by the caller, batching by the simulation \\
    Deterministic execution & Reproducible for a given seed via global seed in \texttt{setup} and per-worker generators \\
    \bottomrule
  \end{tabular*}
  \caption{Design features of the \Krum{} library: simulations.}
\end{table}

\texttt{Simulations} reproduce the training conditions of three published papers~\citep{blanchard2017machine, elmhamdi2018hidden, farhadkhani2023monna}.
Centralized parameter-server and decentralized peer-to-peer MoNNA simulations share the same per-worker data contract: the caller partitions datasets and the simulation batches them.
For MoNNA, let $f$ denote the number of Byzantine workers. Byzantine reach \texttt{all} is the worst case where every Byzantine model reaches every worker, while \texttt{sampled} is gossip with $0$ to $f$ Byzantine models per worker.
All simulations are deterministic for a given seed via per-worker generators.

\subsection{Orchestration}
\label{sec:orchestration-section}

\begin{table}[!htbp]
  \centering
  \footnotesize
  \setlength{\tabcolsep}{3pt}
  \begin{tabular*}{\linewidth}{@{\extracolsep{\fill}} >{\raggedright\arraybackslash}p{3.3cm} >{\raggedright\arraybackslash}p{11cm}}
    \toprule
    \textbf{Feature} & \textbf{Description} \\
    \midrule
    Programmatic sweeps & Experiments declared as Python functions and run with \texttt{Orchestrator.run}; parameters matched to the function signature \\
    Typed metrics & \texttt{(step, value)} samples with enforced dtype and run parameters, retrieved as tabular results \\
    Robust execution & Fail-fast run with named failing parameters; re-run of stale experiments only \\
    \bottomrule
  \end{tabular*}
  \caption{Design features of the \Krum{} library: orchestration.}
\end{table}

A typical campaign involves thousands of simulations, and the code behind them keeps changing: the researcher corrects an algorithm, tries a new idea, or iterates on the plotting.
After each patch, which results are stale and must be re-run?
\texttt{Orchestration} answers this question on the researcher's behalf, keeping results up to date and reproducible without manual bookkeeping.

The orchestration layer connects user-defined experiment functions to simulations and to typed metric collection.
Sweeps are written in plain Python, with one \texttt{Orchestrator.run} call per parameter point, and inside each run \texttt{Metric} records dtype-enforced samples tagged with the run's parameters.
An experiment is re-run only when its result is stale: its code was modified, the software environment drifted, or its last attempt failed.
Execution stops on the first failure and reports the failing parameters.
Results are stored locally on disk, one directory per job, with the parameters in a \texttt{manifest.json} file and the metrics as plain CSV files that can be browsed with standard tools.

\section{Comparison to Related Software}
\label{sec:comparison-section}

Several open-source libraries address parts of the Byzantine-resilient distributed learning stack. \Krum{} combines them and adds an \emph{orchestrator}.
We compare \Krum{} to five representative systems: ByzFL~\citep{byzfl}, FedLab~\citep{fedlab}, Blades~\citep{blades}, FL-Byzantine-Library~\citep{flbyzlib,ozfatura2024rop}, and ByzPy~\citep{byzpy}.
\hyperref[tab:comparison]{Table~\ref*{tab:comparison}} in Appendix~\ref{app:comparison} provides a comparison between known libraries as of August 2026.

Data partitioning is the main example of divergent taxonomies: \Krum{} exposes four partitioners through a unified interface (IID, PerLabels, Dirichlet, and Mixing),
each returning one dataset per worker, while the five other libraries offer two to nine schemes built from the same mechanics of label sorting, Dirichlet proportions, and sharding (Appendix~\ref{app:algorithms}).

For training protocols, the table distinguishes \texttt{faithful}, \texttt{generic}, and \texttt{baselines}. Only \Krum{} is \texttt{faithful}: it reproduces the NeurIPS 2017, ICML 2018, and ICML 2023 protocols~\citep{blanchard2017machine, elmhamdi2018hidden, farhadkhani2023monna}.
The other libraries are \texttt{generic} FedAvg or DSGD loops or \texttt{baselines} suites such as the 10 FL algorithms of FedLab, without reproduction of a specific paper.
\Krum{} and ByzPy are the only two systems that support both parameter-server (PS) and peer-to-peer (P2P) topologies, \Krum{} with a \texttt{faithful} MoNNA implementation and ByzPy with a \texttt{generic} peer-to-peer engine.

Prior taxonomies merge sweep and deployment under orchestration; we separate them. A sweep is a set of independent experiments, whereas deployment is distributed execution.
\Krum{} declares sweeps in Python through \texttt{Orchestrator}, whereas the alternatives rely on file-based or handler-based configuration with filesystem logs.
Only FedLab and ByzPy support multi-host deployment.

To our knowledge, \Krum{} is the only library in this comparison to implement Bulyan, Brute, and Aksel, and to ship the FullGradientNegation and SmallPerturbation attacks. The latter exposes the hidden vulnerability of distance-based aggregation rules.
\Krum{} is a standalone package that depends on PyTorch without forking it, and its documentation references the papers it reproduces.
On raw counts, \Krum{} is smaller than the most comprehensive libraries: FL-Byzantine-Library ships 36 aggregation rules and 22 attacks, ByzFL ships 12 aggregators, 4 pre-aggregators, and 9 attacks. \Krum{} does not currently implement pre-aggregators; its coverage targets the most-cited primitives in the literature with 11 aggregators and 3 faithful protocols.

\section{Conclusion}
\label{sec:conclusion-section}

We presented \Krum{}, an MIT-licensed Python library for Byzantine-resilient distributed machine learning built on PyTorch.
\Krum{}'s three layers provide eleven aggregation rules, five attacks, and four data partitioners; faithful reproductions of the NeurIPS 2017~\citep{blanchard2017machine}, ICML 2018~\citep{elmhamdi2018hidden}, and ICML 2023~\citep{farhadkhani2023monna} protocols; and a programmatic orchestration layer for reproducible parameter sweeps at scale (source code: \url{https://github.com/calicarpa/krum}).

\Krum{}'s orchestration layer makes thousands of reproducible simulations routine: it tracks parameters automatically, records typed metrics, returns tabular sweep results, and re-executes only stale runs.
Future work includes pre-aggregators such as bucketing and clipping. We invite researchers to build their experiments on \Krum{} and welcome contributions of new aggregators, attacks, and simulation protocols.

\acks{
    \Krum{} builds on the experimental code base that Sébastien Rouault
    designed and maintained during his doctoral work, and which supported the
    experiments of several works on Byzantine-resilient learning,
    including~\citet{elmhamdi2018hidden} and~\citet{boussetta2020aksel}.
    Earlier versions of this code base, or its core building blocks
    (aggregation rules, attacks, and the experiment-management layer), have
    since been reused by other researchers in the community. 
    The present library consolidates, modernizes, and documents this work into a
    single, maintained package.     
}

\vskip 0.2in
\bibliographystyle{amsalpha}
\bibliography{biblio}

\appendix

\clearpage
\section{Feature Comparison}
\label{app:comparison}

Table~\ref{tab:comparison} compares \Krum{} with the five systems discussed in Section~\ref{sec:comparison-section}.

\begin{table}[H]
  \centering
  \footnotesize
  \setlength{\tabcolsep}{1.5pt}
  \renewcommand{\arraystretch}{1.15}
  \begin{tabular*}{\linewidth}{@{\extracolsep{\fill}} P{2.1cm}P{1.7cm}P{1.9cm}P{1.7cm}P{1.9cm}P{2.0cm}P{1.7cm}}
    \toprule
    & \textbf{\Krum{}} \textbf{this paper} & ByzFL\hspace{2mm} arXiv 2025 \citep{byzfl} & FedLab JMLR 2023 \citep{fedlab} & Blades IoTDI 2024 \citep{blades} & FL-Byz-Lib TIFS 2024 \citep{ozfatura2024rop} & ByzPy arXiv 2026 \citep{yan2026byzpyscalablemultibackendactor} \\
    \midrule
    \multicolumn{7}{@{}l}{\textit{Primitives}} \\
    \addlinespace[2pt]
    Aggregation rules   & 11 & 12 & 2 & 9 & \textbf{36} & 12 \\
    Attacks             & 5 & 9 & --- & 9 & \textbf{22} & 7 \\
    Pre-aggregators     & --- & 4 & --- & --- & --- & 4 \\
    Model wrapper & \textbf{zero-copy} & flatten & --- & --- & flatten & flatten \\
    Data partitioning   & 4 & 4 & \textbf{9} & 2 & 4 & --- \\
    \midrule
    \multicolumn{7}{@{}l}{\textit{Simulations}} \\
    \addlinespace[2pt]
    Topology            & \textbf{PS+P2P} & PS & PS & PS & PS & \textbf{PS+P2P} \\
    \addlinespace[2pt]
    Training protocols  & \textbf{3 faithful} & 2 generic & 10 baselines & 1 generic (FedAvg + DP) & 1 generic & 2 generic \\
    \midrule
    \multicolumn{7}{@{}l}{\textit{Orchestration}} \\
    \addlinespace[2pt]
    Specification       & \textbf{Python API} & JSON configs & ServerHandler & YAML + Ray & CLI dataclass & DAG sched. \\
    Metric collection   & \textbf{typed \texttt{Metric}} & filesystem & filesystem & filesystem & filesystem & filesystem \\
    Re-run stale &\textbf{\checkmark} & partial & --- & --- & --- & --- \\
    Parallel exps (sweep) & planned & Pool (per config) & --- & Ray Tune & --- & ActorPool (DAG) \\
    Deployment & single host & single host & 3 modes & Ray & --- & 5 backends \\
    \bottomrule
  \end{tabular*}
  \par\smallskip
  {\footnotesize\raggedright PS = parameter server; P2P = peer-to-peer; flatten = flat gradient buffer with copies; partial = skips finished runs only. Counts follow each library's own taxonomy. Bold marks best-in-category.\par
  }
  \caption{Feature comparison of \Krum{} with comparable libraries
  (counts as of August 2026).}
  \label{tab:comparison}
\end{table}

\section{Implemented Algorithms}
\label{app:algorithms}

\subsection*{Aggregation Rules (11)}

\begin{table}[H]
  \centering
  \scriptsize
  \setlength{\tabcolsep}{3pt}
  \renewcommand{\arraystretch}{1.15}
  \begin{tabular*}{\linewidth}{@{\extracolsep{\fill}} >{\raggedright\arraybackslash}p{2.5cm} >{\raggedright\arraybackslash}p{6.6cm} >{\raggedright\arraybackslash}p{2.1cm} >{\raggedright\arraybackslash}p{2.6cm}}
    \toprule
    \textbf{Rule} & \textbf{Mechanism} & \textbf{Resilience} & \textbf{Reference} \\
    \midrule
    Average & Arithmetic mean of the worker gradients & none (baseline) & --- \\
    Median & Coordinate-wise median & $f < n/2$ & --- \\
    TrimmedMean & Drops the $f$ smallest and $f$ largest values per coordinate, averages the rest & $f < n/2$ & \citet{yin2018byzantine} \\
    Krum & Gradient with the smallest sum of squared distances to its $n - f - 2$ closest peers & $n \geq 2f + 3$ & \citet{blanchard2017machine} \\
    MultiKrum & Average of the $m$ gradients with the smallest Krum scores (default $m = n - 2f - 3$; Krum is $m = 1$) & $m \leq n - 2f - 3$ & \citet{blanchard2017machine} \\
    Bulyan & Two-stage: iteratively selects $\theta = n - 2f - 2$ vectors via MultiKrum, then coordinate-wise trimmed mean & $n \geq 4f + 3$ & \citet{elmhamdi2018hidden} \\
    Brute & Enumerates all $\binom{n}{n-f}$ subsets, returns the mean of the subset with minimum diameter & $f < n/2$ & \citet{elmhamdi2018hidden} \\
    GeoMed & Geometric median via smoothed Weiszfeld iterations (RFA oracle); unconstrained minimizer in $\mathbb{R}^d$ & $f < n/2$ & \citet{weiszfeld1937point,pillutla2022robust} \\
    Medoid & Vector-level medoid: the submitted gradient minimizing the sum of distances to all others & none (baseline) & \citet{xie2018generalized,blanchard2017machine} \\
    Aksel & Coordinate-wise median as pivot, then average of the $n - f$ gradients closest to the pivot; $\mathcal{O}(nd)$ & $n > 2f$ & \citet{boussetta2020aksel} \\
    NNA (Nearest Neighbor Average) & Average of the \texttt{num\_closest} vectors nearest to a pivot (MoNNA uses $n - 2f$) & caller policy & \citet{farhadkhani2023monna} \\
    \bottomrule
  \end{tabular*}
  \caption{The eleven aggregation rules implemented in \Krum{}. Entries of the
  form $f<n/2$ in the resilience column state a robustness guarantee,
  $n \ge 2f+3$ an applicability condition, and \texttt{caller policy}
  leaves the choice to the user.}
  \label{tab:aggregators}
\end{table}

\subsection*{Attack Strategies (5)}

\begin{table}[H]
  \centering
  \scriptsize
  \setlength{\tabcolsep}{3pt}
  \renewcommand{\arraystretch}{1.15}
  \begin{tabular*}{\linewidth}{@{\extracolsep{\fill}} >{\raggedright\arraybackslash}p{2.9cm} >{\raggedright\arraybackslash}p{8.3cm} >{\raggedright\arraybackslash}p{2.6cm}}
    \toprule
    \textbf{Attack} & \textbf{Mechanism} & \textbf{Reference} \\
    \midrule
    SignFlip & Negation of the coordinate-wise honest mean, with an optional scale factor; all Byzantine workers send the same vector & \citet{xie2019fall} \\
    ALIE & Perturbs the honest coordinate-wise mean by $z \sigma$ (statistics-oracle variant: the attacker knows the full honest distribution) & \citet{baruch2019alie} \\
    Gaussian & Isotropic Gaussian noise with configurable mean and standard deviation; independent of the honest gradients (agnostic baseline) & --- \\
    FullGradientNegation & Sends $-\kappa \cdot g_\text{full}$, the negated full-dataset gradient scaled by $\kappa$ (default $100$); assumes knowledge of $g_\text{full}$ & \citet{elmhamdi2018hidden} \\
    SmallPerturbation & Sends $B(\gamma) = \frac{1}{n-f}\sum V_i + \gamma E$, with a boundary search for the largest $\gamma$ still selected by the target aggregator; exploits the curse of dimensionality & \citet{elmhamdi2018hidden} \\
    \bottomrule
  \end{tabular*}
  \caption{The five Byzantine attack strategies implemented in \Krum{}.}
  \label{tab:attacks}
\end{table}

\subsection*{Standard Models (6)}

\begin{table}[H]
  \centering
  \scriptsize
  \setlength{\tabcolsep}{3pt}
  \renewcommand{\arraystretch}{1.15}
  \begin{tabular*}{\linewidth}{@{\extracolsep{\fill}} >{\raggedright\arraybackslash}p{3.4cm} >{\raggedright\arraybackslash}p{7.2cm} >{\raggedright\arraybackslash}p{3.2cm}}
    \toprule
    \textbf{Model} & \textbf{Architecture} & \textbf{Origin} \\
    \midrule
    \texttt{Krum2017MLPMnist} & 2-layer MLP ($784 \to 100 \to 10$, ReLU), $\approx 8 \times 10^4$ parameters & \citet{blanchard2017machine} \\
    \texttt{Krum2017MLPSpambase} & 2-hidden-layer MLP ($57 \to 20 \to 20 \to 2$) for the Spambase dataset & \citet{blanchard2017machine} \\
    \texttt{Krum2017CNN} & 2 convolutional + 3 fully connected layers for CIFAR-10 & \citet{elmhamdi2018hidden} \\
    \texttt{Monna2023SmallMnist} & Small CPU-friendly MLP ($784 \to 128 \to 10$, ReLU); a lightweight variant for quick experiments & --- \\
    \texttt{Monna2023CNNMnist} & \texttt{C(20)-R-M-C(20)-R-M-L(500)-R-L(10)} for MNIST (Appendix D.2 of the paper) & \citet{farhadkhani2023monna} \\
    \texttt{Monna2023CNNCifar10} & 4 convolutional + 2 fully connected layers with batch normalization and dropout, for CIFAR-10 (Appendix D.2 of the paper) & \citet{farhadkhani2023monna} \\
    \bottomrule
  \end{tabular*}
  \caption{The six standard model architectures bundled with \Krum{}. R = ReLU, M = max pooling, L = linear layer, C(k) = convolution with $k$ filters.}
  \label{tab:models}
\end{table}

\subsection*{Data Partitioners (4)}

\begin{table}[H]
  \centering
  \scriptsize
  \setlength{\tabcolsep}{3pt}
  \renewcommand{\arraystretch}{1.15}
  \begin{tabular*}{\linewidth}{@{\extracolsep{\fill}} >{\raggedright\arraybackslash}p{3.2cm} >{\raggedright\arraybackslash}p{8.0cm} >{\raggedright\arraybackslash}p{2.6cm}}
    \toprule
    \textbf{Partitioner} & \textbf{Mechanism} & \textbf{Distribution} \\
    \midrule
    \texttt{IidPartitioner} & Shuffle then split into equal-size shards & IID \\
    \texttt{PerLabelsPartitioner} & Sort by label, shard with granularity $\lambda \in [0,1]$ (geometric interpolation of shard count); $\lambda=1$ recovers IID, $\lambda=0$ pathological skew & non-IID \\
    \texttt{DirichletPartitioner} & Per-class $\mathrm{Dirichlet}(\alpha)$ proportion vectors; small $\alpha$ yields extreme imbalance and may give zero samples to a worker & non-IID \\
    \texttt{MixingPartitioner} & Interpolate between any two partitioners via $\gamma \in [0,1]$ split & IID $\leftrightarrow$ non-IID \\
    \bottomrule
  \end{tabular*}
  \caption{The four data partitioning strategies implemented in \Krum{}. IID denotes independent and identically distributed; non-IID strategies expose a continuous control between IID and pathological skew.}
  \label{tab:partitioners}
\end{table}

\section{Extended Code Example}
\label{app:example-code}

The following example demonstrates the orchestration layer: it runs a parameter sweep over aggregators and attacks, collects metrics, and produces metric tables (convertible to pandas or CSV) for analysis.

\begingroup
\small
\begin{verbatim}
from torchvision import datasets, transforms
from krum.orchestration import Metric, Orchestrator
from krum.primitives.aggregators.average import Average
from krum.primitives.aggregators.bulyan import Bulyan
from krum.primitives.aggregators.krum import Krum
from krum.primitives.attacks.alie import ALIEAttack
from krum.primitives.attacks.sign_flip import SignFlipAttack
from krum.primitives.data_partitioners.iid import IidPartitioner
# Non-IID: from krum.primitives.data_partitioners.dirichlet import \
#     DirichletPartitioner
from krum.primitives.models.mlp import Krum2017MLPMnist
from krum.simulations.centralised.krum_nips_2017 import KrumSimulation

def my_experiment(n, f, aggregator, attack, rounds=100, seed=42):
    """One Byzantine-resilient run (IID here, Dirichlet swap in one line)."""
    train_set = datasets.MNIST("data", train=True, download=True,
                               transform=transforms.ToTensor())
    test_set = datasets.MNIST("data", train=False, download=True,
                              transform=transforms.ToTensor())
    worker_datasets = IidPartitioner.partition(train_set, n=n, seed=seed)
    # worker_datasets = DirichletPartitioner.partition(
    #     train_set, n=n, alpha=0.5, seed=seed)
    sim = KrumSimulation(
        model_cls=Krum2017MLPMnist, train_datasets=worker_datasets,
        test_set=test_set, aggregator=aggregator, attack=attack,
        n=n, f=f, rounds=rounds, batch_size=32, lr=0.1, seed=seed,
    )
    sim.setup()
    loss = Metric("loss", dtype=float)
    accuracy = Metric("accuracy", dtype=float)
    for step in range(rounds):
        sim.step()
        if step % 10 == 0:
            test_loss, test_accuracy = sim.evaluate()
            loss.push(step, test_loss)
            accuracy.push(step, test_accuracy)

if __name__ == "__main__":
    with Orchestrator("krum_byzantine_study") as orch:
        for n, f in [(10, 0), (10, 2), (20, 3)]:
            for aggregator in [Average, Krum, Bulyan]:
                if aggregator is Bulyan and n < 4 * f + 3:
                    continue  # Bulyan requires n >= 4f + 3
                attacks = [None] if f == 0 else [ALIEAttack, SignFlipAttack]
                for attack in attacks:
                    orch.run(my_experiment, n=n, f=f,
                             aggregator=aggregator, attack=attack)
        print(orch.drain().report())  # one line per job, with its status

    # columns: [step, value, n, f, aggregator, attack, rounds, seed, job_key]
    loss_df = orch.get("loss").to_pandas()
    acc_df = orch.get("accuracy").to_pandas()

    # Classes read back by their short name, so they can be filtered as strings
    krum_alie = loss_df.query("aggregator == 'Krum' and attack == 'ALIEAttack'")
    by_config = ["aggregator", "attack"]
    mean_loss = (loss_df.groupby(by_config + ["step"], dropna=False)["value"]
                 .mean().reset_index())
    final_loss = (loss_df[loss_df["step"] >= 90]
                  .groupby(by_config, dropna=False)["value"]
                  .mean().sort_values())
    merged = loss_df.rename(columns={"value": "loss"}).merge(
        acc_df[["job_key", "step", "value"]]
        .rename(columns={"value": "accuracy"}),
        on=["job_key", "step"],
    )
\end{verbatim}
\endgroup

The orchestrator resolves each run against the experiment function's signature, so defaulted arguments are tracked like explicit ones, and merges all run parameters with the collected metrics. Filtering and aggregation then use standard pandas operations.
A call to \texttt{get} reads only the jobs enqueued in that sweep: the store keeps one folder per version of an experiment, and reading them all would mix results from different versions of the code. 

\section{Reproduction Graphs}
\label{app:example-graphs}

The next three case studies reproduce results from the Byzantine-resilient distributed learning literature. Each states its training conditions and the phenomenon it recovers; every run is deterministic for a fixed seed.

\subsection{Blanchard et al.\ (NeurIPS 2017): MultiKrum versus Average}
\label{app:repro-2017}

The setup follows the Spambase protocol of \citet{blanchard2017machine} in the centralized regime: $57 \to 20 \to 20 \to 2$ MLP, $80/20$ split with standardized features, $n = 20$ workers of which $f \in \{0, 6\}$ are Byzantine, sign-flip attack of amplitude $10$, $300$ rounds with fixed step size $0.01$, batch size $3$ per worker, evaluation every $15$ rounds, weight decay $10^{-4}$, Xavier initialization, IID partitioning, and seed $42$. MultiKrum runs with $m = n - f$, the paper's choice for its Figure~6: $m = 14$ under attack and $m = 20$ without, where it coincides with Average.

Without attack, both rules converge together (test loss $0.81 \to 0.44$, accuracy $0.82$). With $f = 6$, their trajectories diverge: attacked Average blows up between rounds $30$ and $45$ (weights undefined, \emph{NaN}, from round $60$) while attacked MultiKrum holds at $\approx 0.77$ test accuracy. The jump in attacked Average's accuracy from $0.40$ to a $0.60$ plateau is an artifact: once the weights are undefined, predictions collapse onto the dataset majority class.

\begin{figure}[!htbp]
  \centering
  \includegraphics[width=\textwidth]{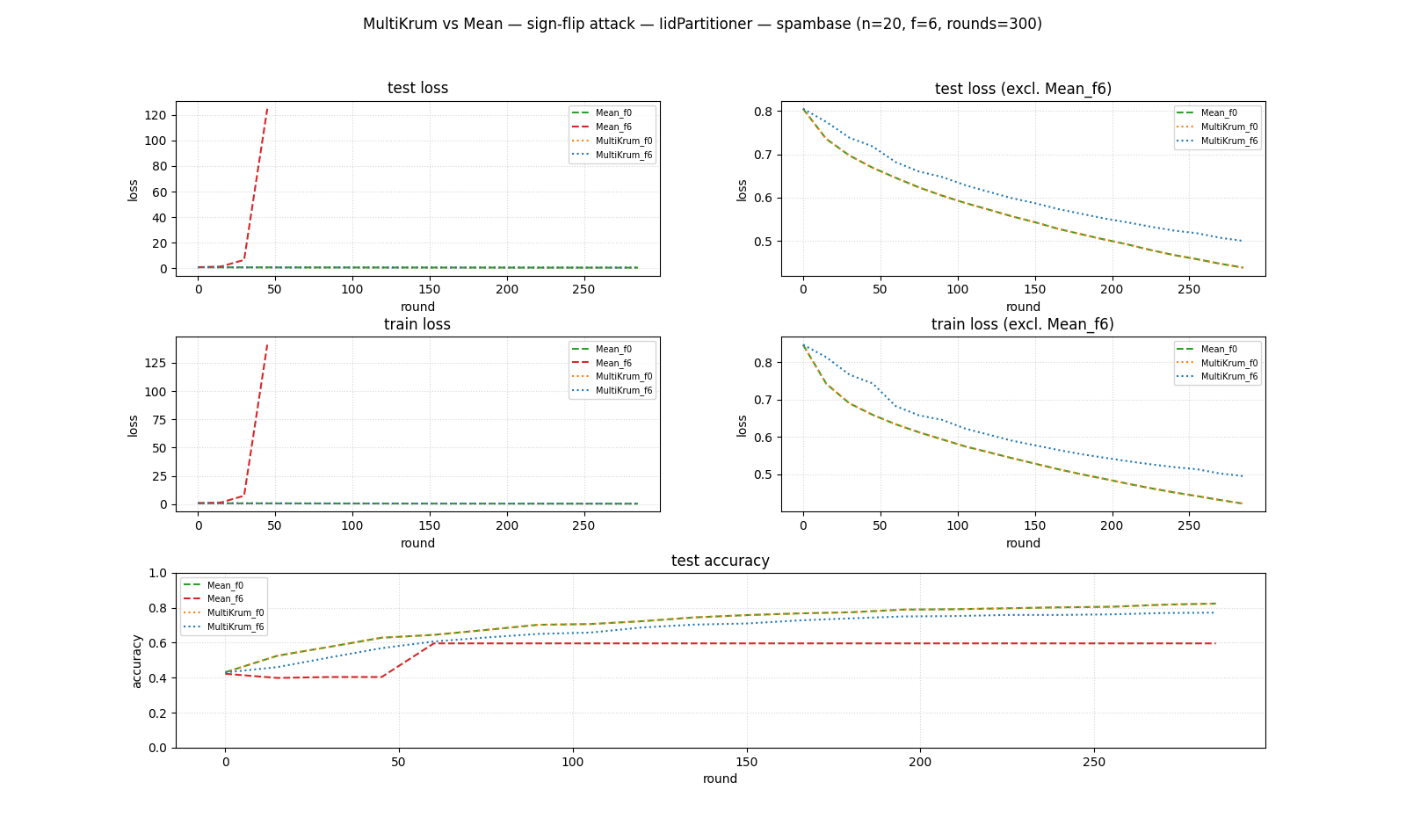}
  \caption{Spambase under sign-flip attack ($n = 20$, $f = 6$, $m = 14$, $300$ rounds, seed $42$): train and test loss, shown with and without the diverging attacked Average, and test accuracy. Attacked MultiKrum reaches $\approx 0.77$.}
  \label{fig:krum_nips_2017}
\end{figure}

\subsection{El Mhamdi et al.\ (ICML 2018): MultiKrum versus Bulyan}
\label{app:repro-2018}

The ICML 2018 protocol of \citet{elmhamdi2018hidden} runs in the centralized regime: full MNIST ($60000/10000$ examples, normalized), $784 \to 100 \to 10$ MLP, $n = 39$ workers of which $f \in \{0, 9\}$ are Byzantine ($n = 4f + 3$, Bulyan's bound), MultiKrum with $m = 1$ (\emph{i.e.}\ Krum), small-perturbation attack at fixed $\gamma = 4$, $300$ rounds, batch size $32$ per worker, evaluation every $10$ rounds, initial step size $0.1$ with Robbins--Monro decay, IID partitioning, and seed $42$. The same attack, calibrated against MultiKrum, hits Bulyan ($m = 1$, declared budget $9$); healthy Average is the unattacked baseline. Fixing $\gamma$ is the main simplification of the protocol: the value sits below the measured round-$0$ admission boundary $\gamma_m \approx 6.3$, while at $\gamma = 280$ the malicious Krum score exceeds $1.5 \cdot 10^{6}$ against $\approx 1.2 \cdot 10^{3}$ for the best honest score, so the attack is rejected outright.

Healthy Average reaches test loss $\approx 0.19$ and accuracy $\approx 0.95$. Attacked MultiKrum seems to learn, then plateaus at accuracy $\approx 0.90$, five points behind the baseline, with test loss $\approx 0.40$; Bulyan tracks the baseline on all three panels (loss $\approx 0.21$, accuracy $\approx 0.94$). At $m = 1$ MultiKrum outputs the malicious vector itself, so every step is poisoned on one coordinate, while Bulyan's coordinate-wise trimmed mean detects the shifted coordinate and filters it. ``Diverge'' here does not mean a loss explosion, which would be trivially detectable; it means a quiet convergence to a degraded solution that only comparison against the healthy baseline reveals. That discretion is what earns the phenomenon its name: hidden vulnerability.

\begin{figure}[!htbp]
  \centering
  \includegraphics[width=\textwidth]{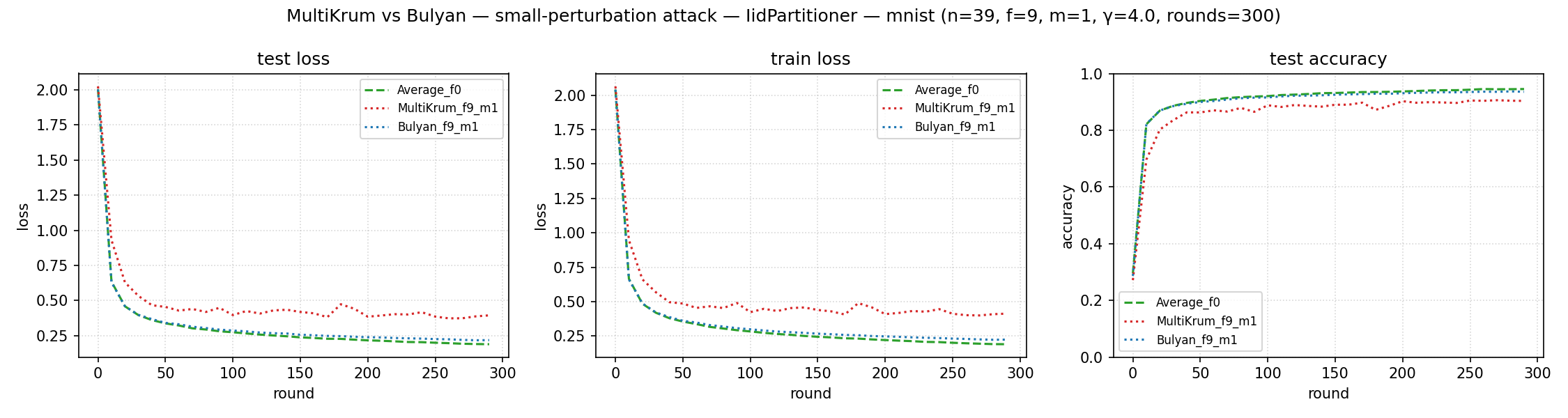}
  \caption{Hidden vulnerability on MNIST ($n = 39$, $f = 9$, $m = 1$, $\gamma = 4$, $300$ rounds, seed $42$): train and test loss, and test accuracy. Attacked MultiKrum plateaus at $\approx 0.90$; Bulyan stays near the healthy baseline.}
  \label{fig:hidden_vulnerability_icml_2018}
\end{figure}

\subsection{Farhadkhani et al.\ (ICML 2023): Decentralized MoNNA}
\label{app:repro-2023}

The MoNNA conditions of \citet{farhadkhani2023monna} run at reduced scale in the decentralized regime: same algorithmic blocks (NNA mixing, Polyak momentum, Dirichlet heterogeneity) with a smaller model, fewer nodes, and fewer rounds. We use MNIST with $4096$ train and $1024$ test examples (tensor conversion only, no normalization), $784 \to 128 \to 10$ MLP instead of the paper's CNN, $n = 16$ workers of which $f \in \{0, 5\}$ are Byzantine, NNA keeping $n - 2f = 6$ models out of $n - f = 11$ received versus Average, sign-flip attack of amplitude $1$ in the worst case (every Byzantine model reaches every worker), local step with momentum $\beta = 0.99$ and $\eta = 0.5$, $200$ rounds evaluated at round $1$ then every $10$ rounds, batch sizes $32$ (train) and $256$ (test), no weight decay, Dirichlet $\alpha = 1$, and seed $0$. There is no global model in the decentralized regime; each point averages the local models of the honest workers.

With no attacker, both rules converge together to $\approx 0.87$ accuracy. Under attack, Average never takes off (accuracy $\approx 0.10$, chance level on ten classes, losses frozen at their initial value). NNA learns with a marked initial delay and finishes at $\approx 0.84$, three points off the healthy curves; the gap peaks near twenty points around rounds $30$--$45$. As long as adversarial models stay a minority of the received models, nearest-neighbor mixing isolates them and learning tracks its healthy trajectory.

\begin{figure}[!htbp]
  \centering
  \includegraphics[width=\textwidth]{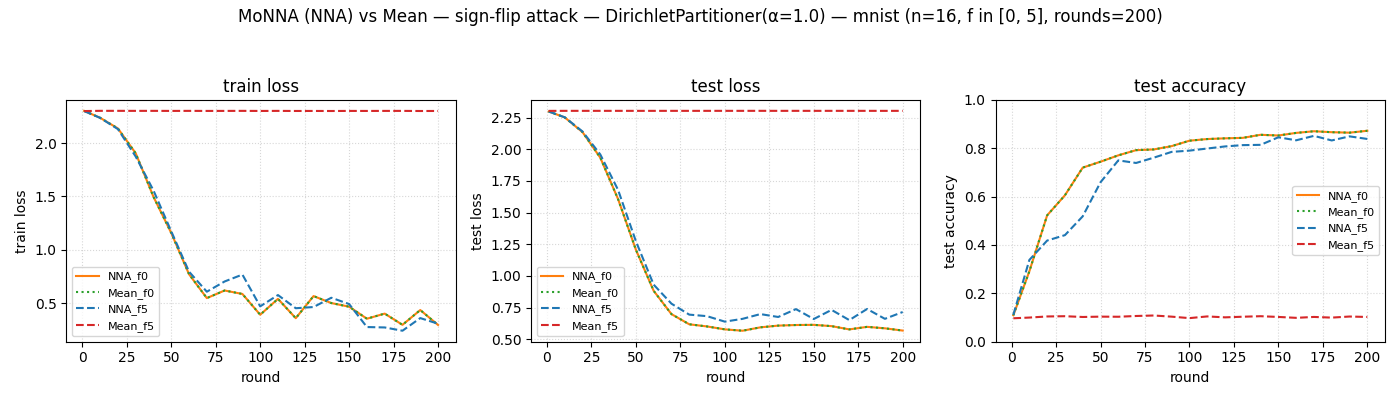}
  \caption{Decentralized MoNNA on MNIST ($n = 16$, $f = 5$, $200$ rounds, seed $0$, Dirichlet $\alpha = 1$): train and test loss, and test accuracy. Attacked Average stays at chance ($\approx 0.10$); NNA reaches $\approx 0.84$.}
  \label{fig:monna_icml_2023}
\end{figure}

These three reproductions check the simulation layer against the protocols it claims to implement: divergence versus convergence (Figure~\ref{fig:krum_nips_2017}), admission versus filtering (Figure~\ref{fig:hidden_vulnerability_icml_2018}), and collapse to chance versus a healthy trajectory (Figure~\ref{fig:monna_icml_2023}).

\end{document}